\documentclass[10pt,twocolumn,letterpaper]{article}
\PassOptionsToPackage{table,dvipsnames}{xcolor}
\usepackage{cvpr}

\usepackage[T1]{fontenc}
\usepackage{microtype}
\usepackage{tabularx,multirow,adjustbox}
\usepackage{pifont}
\definecolor{lightgray}{gray}{0.96}
\definecolor{darkred}{RGB}{220,20,60}

\definecolor{cvprblue}{rgb}{0.21,0.49,0.74}
\usepackage[breaklinks,colorlinks,allcolors=cvprblue,hyperfootnotes=false]{hyperref}
\title{FIRE: Adapting Referring Video Object Segmentation to Egocentric Videos\\via FIlter–REfine}
\newcommand{\AuthorMetadata}{Keshen Zhou, Zhuqiang Lu, Yu Luo, Hui Ye, Xiu-Chuan Li, Lintao Wang, Kun Hu, Zhiyong Wang}
\newcommand{\AuthorBlock}{%
  Keshen~Zhou$^{1}$\quad Zhuqiang~Lu$^{1}$\quad Yu~Luo$^{1}$\quad Hui~Ye$^{1}$\\
  Xiu-Chuan~Li$^{1}$\quad Lintao~Wang$^{1}$\quad Kun~Hu$^{2}$\quad Zhiyong~Wang$^{1,\ast}$\\[3pt]
  {\normalsize $^{1}$University of Sydney, Australia\qquad $^{2}$Edith Cowan University, Australia}%
}

\author{\AuthorBlock}
\hypersetup{
  pdftitle={FIRE: Adapting Referring Video Object Segmentation to Egocentric Videos via FIlter–REfine},
  pdfauthor={\AuthorMetadata}
}

\begin{document}
\maketitle
{\renewcommand{\thefootnote}{\ensuremath{\ast}}\footnotetext{Corresponding author.\quad The code will be made publicly available.}}

\begin{abstract}
Referring Video Object Segmentation (RVOS) models achieve strong performance on exocentric videos but suffer substantial performance degradation in egocentric videos.
We find that this degradation largely stems from distinct temporal patterns in the two settings:
while target objects tend to remain continuously visible with smooth changes in appearance and position in exocentric videos, they frequently disappear and reappear with abrupt changes in egocentric videos.
RVOS models tend to produce false-positive predictions when targets disappear and inaccurate segmentation masks when they reappear.
Mainstream RVOS models exploit temporal information primarily through memory banks, which retain model predictions on selected frames as references to guide segmentation throughout the video.
The volatile temporal patterns of egocentric videos place great demands on reference quality.
To track and segment target objects amid abrupt changes across frames, we need references that not only contain reliable predictions but also provide effective guidance across substantial temporal changes.
Motivated by this insight, we propose FIRE (FIlter–REfine), a framework that adapts RVOS models to egocentric videos by improving reference selection at test time.
FIlter leverages target-presence information encoded in vision-language aligned features to exclude frames where the target is likely absent.
REfine further identifies suitable references among the remaining candidates by evaluating bidirectional propagation consistency.
With such references, RVOS models can better suppress false-positive predictions during target absence and accurately recover the target upon its reappearance, thereby substantially improving performance in egocentric scenarios.

\end{abstract}

\section{Introduction}
\label{sec:intro}

\begin{figure}[t]
\centering
\includegraphics[width=\linewidth]{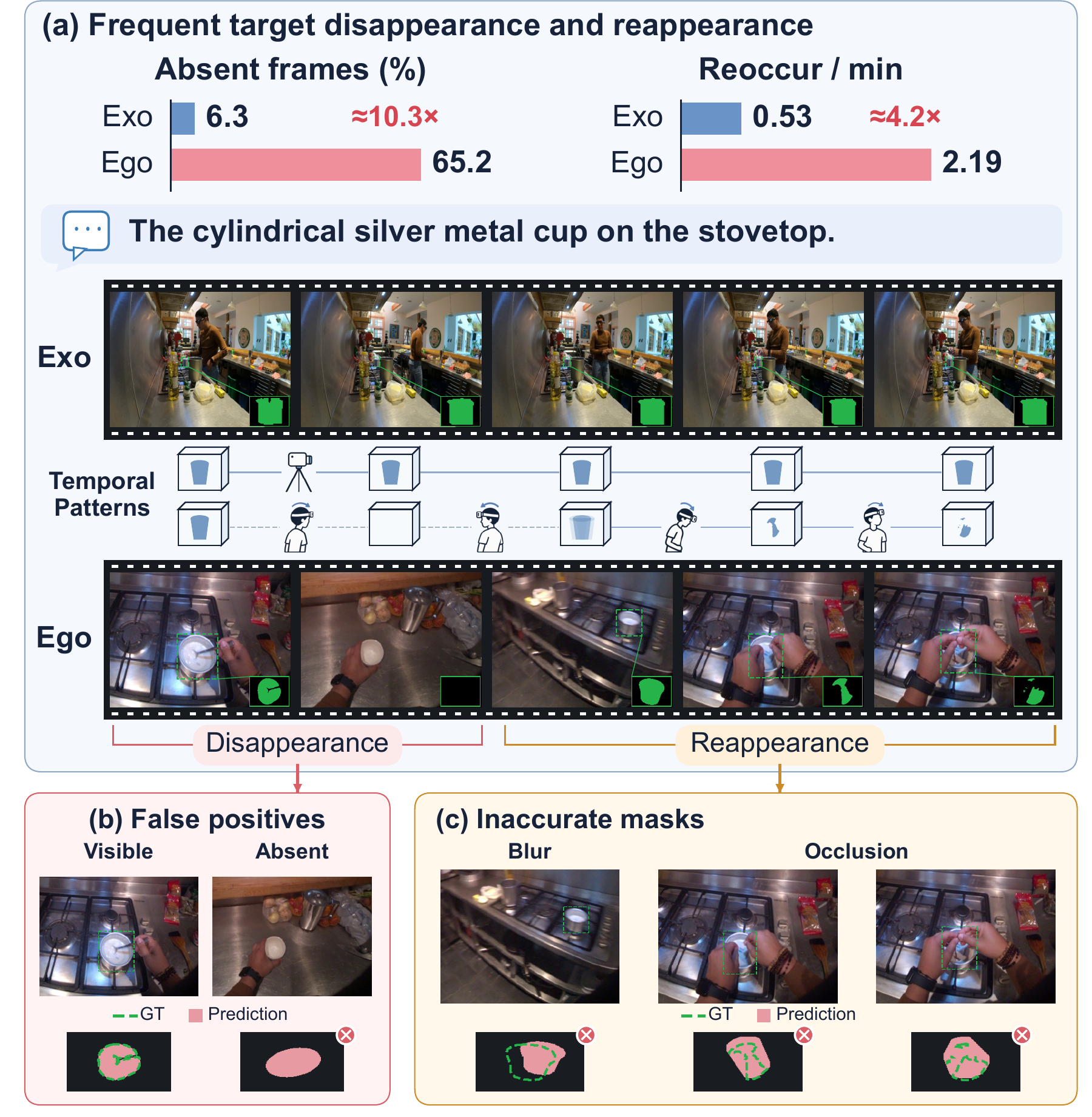}
\caption{\textbf{Distinct temporal patterns and resulting failure modes in egocentric RVOS.}
  \textbf{(a) Frequent target disappearance and reappearance:} While target objects tend to remain continuously visible in exocentric videos, they frequently disappear and reappear in egocentric videos due to rapid camera motion and hand-object interactions.
  \textbf{(b) False positives:} When the target disappears, existing RVOS models often fail to recognize its absence and still predict foreground masks on target-absent frames.
  \textbf{(c) Inaccurate masks:} When the target reappears, existing RVOS models often predict inaccurate foreground masks.}
\label{fig:motivation}
\end{figure}

Referring video object segmentation (RVOS)~\cite{wu2022referformer,seo2020urvos,ding2023mevis,khoreva2019refdavis} aims to segment a target object throughout a video based on a natural language expression.
Recent RVOS models~\cite{bai2024videolisa,yuan2026sa2va,wang2026x2sam} have achieved strong performance on exocentric (third-person) videos~\cite{seo2020urvos,khoreva2019refdavis,ding2023mevis}.
However, many real-world applications, such as wearable assistance~\cite{wang2023holoassist}, mixed-reality guidance~\cite{bohus2024sigma_vrw}, and embodied AI~\cite{shridhar2020alfred}, involve egocentric (first-person) videos, where conventional RVOS models suffer substantial performance degradation.
This limitation has motivated growing research interest in adapting RVOS models to egocentric scenarios.
Existing approaches primarily rely on supervised fine-tuning~\cite{liang2025egomask} or auxiliary modules~\cite{ouyang2024actionvos,liu2025ceres} tailored to first-person visual and linguistic biases.
Despite these efforts, performance gains remain limited~\cite{liang2025egomask,ouyang2024actionvos}, leaving a substantial gap between exocentric and egocentric scenarios.

We first investigate the sources of this performance degradation.
Through a comparative analysis, we identify a striking difference in temporal patterns between exocentric and egocentric videos, as illustrated in Fig.~\ref{fig:motivation}(a).
In exocentric videos, target objects tend to remain continuously visible, with relatively smooth changes in appearance and position over time.
In egocentric videos, however, target objects frequently disappear and reappear due to head movements and hand-object interactions, accompanied by abrupt changes in appearance and position.
Quantitatively, egocentric videos exhibit over $10\times$ more target-absent frames and $4.2\times$ more reappearances per minute than exocentric videos~\cite{exoego4d,liang2025longrvos,ding2023mevis}.
These findings are consistent with the fragmented trajectories observed in EgoMask~\cite{liang2025egomask}.
Such frequent disappearance and reappearance give rise to two recurring failure modes when adapting existing RVOS models to egocentric videos, as illustrated in Fig.~\ref{fig:motivation}(b) and (c).
First, when a target disappears, existing RVOS models often fail to recognize its absence and continue to predict foreground masks, resulting in false-positive predictions.
Second, when the target reappears, the models struggle to relocate and segment it, leading to inaccurate predictions.

Mainstream RVOS models~\cite{yuan2026sa2va,wang2026x2sam} typically employ a pretrained vision-language model (VLM) followed by a mask decoder and a memory bank.
The memory bank exploits temporal information by retaining model predictions on selected frames as references to guide segmentation throughout the video.
Conventional RVOS models often adopt simple reference selection strategies, such as using the initial frames, without explicitly assessing reference quality.
While such strategies work reasonably well for exocentric videos with relatively stable temporal patterns, they struggle with the more volatile temporal patterns of egocentric videos.
To track and segment target objects amid abrupt changes across frames, we need references that are not only reliable but also effective.
First, high-quality references should contain accurate predictions, as erroneous predictions, such as false-positive masks during target absence or inaccurate masks during target presence, can propagate errors to other frames.
Second, high-quality references should provide effective guidance across substantial temporal changes, as even accurate predictions may offer little useful information for segmenting other frames.
For example, a correctly predicted target-absent frame contains no information about the target, while an accurately segmented target may still provide limited guidance if its appearance differs substantially from that in other frames.

Guided by this principle, we propose \textbf{FIRE} (\textbf{FI}lter--\textbf{RE}fine), a framework that adapts RVOS models to egocentric videos by improving reference selection without retraining or additional networks.
First, by examining features across pipeline stages, we find that text-conditioned latent features in intermediate VLM layers strongly encode whether the referred object is present.
\textbf{FIlter} leverages such target-presence information to exclude frames where the target is likely absent.
Second, motivated by the intuition that high-quality references should provide consistent segmentation guidance across frames,
\textbf{REfine} evaluates bidirectional propagation consistency among the remaining candidates, retaining only those whose propagated masks agree on overlapping frames.
With such references, RVOS models can better suppress false-positive predictions during target absence and accurately recover the target upon its reappearance, thereby substantially mitigating performance degradation in egocentric scenarios. Extensive experiments on egocentric benchmarks demonstrate substantial improvements across mainstream RVOS models.

Our main contributions are summarized as follows:
\begin{itemize}
	\item We find that the performance degradation of RVOS models from exocentric to egocentric videos largely stems from differences in temporal patterns between the two settings: target objects disappear and reappear much more frequently in egocentric videos than in exocentric videos.
	\item We propose \textbf{FIRE} (\textbf{FI}lter--\textbf{RE}fine), a framework that adapts RVOS models to egocentric videos by improving reference selection. It first \emph{filters} out likely absent frames and then \emph{refines} the remaining candidates to identify high-quality references.
	\item Without parameter updates or additional networks, \textbf{FIRE} integrates into mainstream RVOS pipelines and achieves consistent, substantial improvements across egocentric RVOS benchmarks.
\end{itemize}

\begin{figure*}[t]
  \centering
  \includegraphics[width=\textwidth]{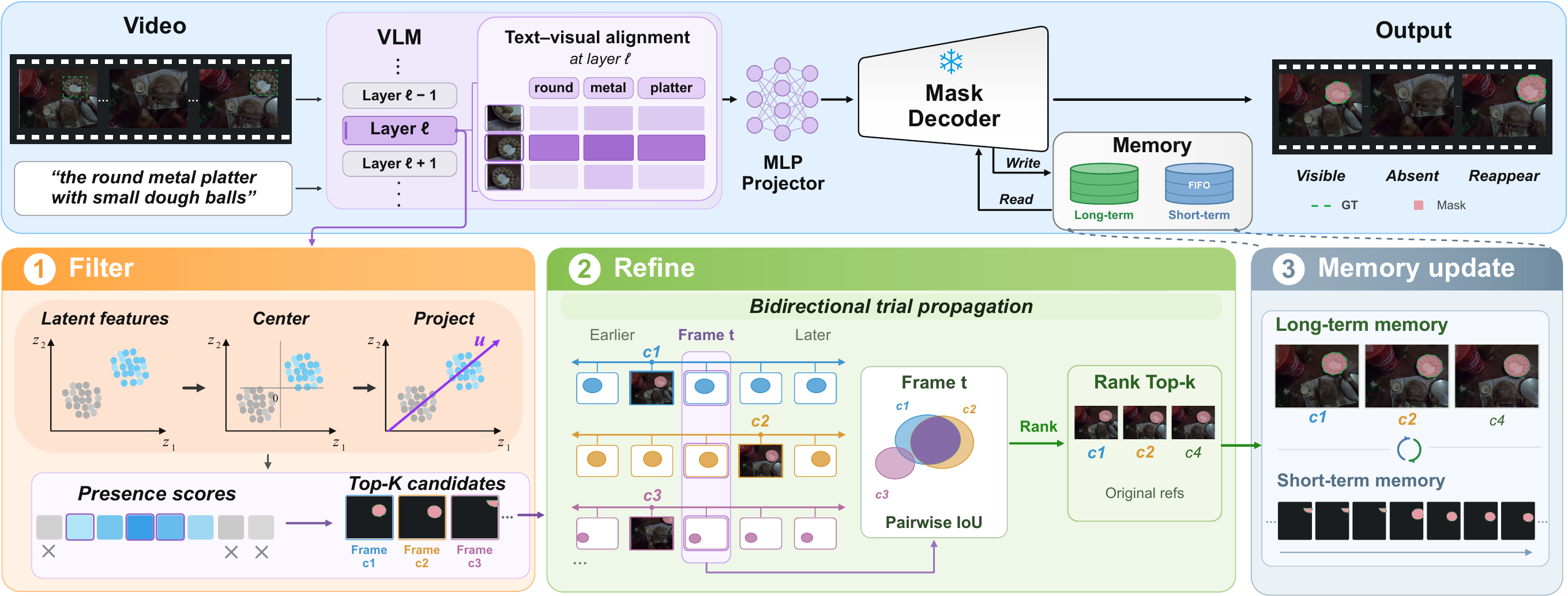}
  \caption{\textbf{Overview of FIRE.}
  \textbf{Top:} A frozen VLM-based RVOS pipeline predicts masks from video frames and a referring expression, using a memory bank for temporal propagation.
  \textbf{Bottom:} FIRE selects reliable and effective references at test time through two stages.
  \textbf{(1)~FIlter} extracts vision-language aligned latent features from an intermediate VLM layer and converts them into target-presence signals through centering and projection.
  These signals are used to exclude frames where the referred object is likely absent, retaining the top-$K$ candidates for REfine.
  \textbf{(2)~REfine} compares masks obtained by short-range bidirectional propagation on shared frames and selects the top-$k$ references with the highest consistency scores.
  \textbf{(3)~Memory update} stores these references in long-term memory $\mathcal{M}^{\mathrm{long}}$, which works with FIFO short-term memory $\mathcal{M}^{\mathrm{short}}$ to guide full-video propagation.}
  \label{fig:method}
\end{figure*}

\section{Related Work}
\label{sec:related}

\noindent\textbf{Egocentric Referring Video Object Segmentation.}
Referring video object segmentation (RVOS) has progressed from task-specific cross-modal fusion~\cite{seo2020urvos,wu2022referformer,liang2025referdino} to decoupled pipelines that pair pretrained vision-language models (VLMs) with promptable mask decoders~\cite{ravi2025sam2,mask2former,sam3}.
Recent methods either extend image-level grounding models~\cite{lai2024lisa,yuan2026instructsam} with mask propagation or train unified video segmenters~\cite{bai2024videolisa,yan2024visa,yuan2026sa2va,wang2026x2sam}.
While effective on exocentric benchmarks, these models suffer substantial performance degradation on egocentric videos~\cite{liang2025egomask}.
Existing efforts~\cite{liang2025egomask,ouyang2024actionvos,liu2025ceres} address this gap mainly through training-time adaptation.
For instance, EgoMask~\cite{liang2025egomask} curates an egocentric training split to fine-tune RVOS methods~\cite{yuan2026sa2va,bai2024videolisa,ren2024groundedsam}, whereas ActionVOS~\cite{ouyang2024actionvos} and CERES~\cite{liu2025ceres} introduce additional learnable modules for action-aware segmentation.
However, these approaches require costly annotations or architectural modifications without directly addressing the temporal shift in egocentric videos, where target objects frequently disappear and reappear.
Instead of updating model parameters, we adapt frozen RVOS models at test time by redesigning how reference frames are selected into the memory bank across frequent visibility transitions.

\noindent\textbf{Temporal Modeling in Video Segmentation.}
Mainstream video segmentation models capture temporal dependencies through cross-frame query propagation~\cite{wu2022referformer,liang2025referdino}, keyframe or clip conditioning~\cite{yuan2026sa2va,wang2026x2sam}, and memory banks that store selected frames as references~\cite{cheng2022xmem,ravi2025sam2}.
These mechanisms generally assume that the target remains visible across frames.
In egocentric videos, however, targets frequently leave and re-enter the field of view~\cite{darkhalil2022visor,tang2023egotracks,liang2025egomask}, which leads to false-positive predictions during target absence and inaccurate masks upon reappearance under blur and occlusion.
To prevent erroneous predictions from corrupting memory under occlusions, state changes~\cite{tokmakov2023vost}, or distractors, recent methods either restrict memory capacity~\cite{zhou2024rmem} or filter memory updates using post-decoding heuristics, such as mask geometry~\cite{videnovic2025distractor,alansari2026sentry}, cumulative decoder confidence~\cite{ding2025sam2long}, and IoU-based anchor verification~\cite{hong2026virst}.
Yet capacity limits alone cannot block false-positive masks during target absence.
Meanwhile, post-decoding confidence and single-frame mask cues are often unreliable in egocentric RVOS, as target-presence information encoded in VLM latent features~\cite{li2023iti} weakens at the decoder output and single-frame masks under blur or occlusion may fail to propagate consistently.
To address both issues, our \textbf{FIRE} (\textbf{FI}lter--\textbf{RE}fine) framework reconstructs the memory bank by first extracting target-presence signals from VLM latent features to exclude target-absent frames (\textbf{FI}lter) and then evaluating bidirectional propagation consistency among the remaining candidates to retain reliable references (\textbf{RE}fine).

\section{Methodology}
\label{sec:method}

\subsection{Preliminaries}
\label{sec:pre}

Given an egocentric video $\{I_t\}_{t=1}^{T}$ and a referring expression $L$, egocentric referring video object segmentation (Ego-RVOS)~\cite{ouyang2024actionvos,liang2025egomask} aims to predict a sequence of binary masks $\{\hat{\mathbf{M}}_t\}_{t=1}^{T}$ for the referred object, outputting an empty mask whenever the object is absent.
Existing Ego-RVOS approaches~\cite{liang2025egomask} primarily adapt mainstream VLM-based RVOS pipelines~\cite{lai2024lisa,yan2024visa,bai2024videolisa,yuan2026sa2va}, which consist of a pretrained VLM, a SAM-based mask decoder~\cite{kirillov2023sam,ravi2025sam2}, and a memory bank~\cite{cheng2022xmem,sam3}.
During video inference, rather than running the VLM on every frame, these pipelines apply the VLM only to a subset of frames $\mathcal{T} \subset \{1, \dots, T\}$, and store the resulting predictions as references in the memory bank to propagate masks across the remaining frames through three stages:
\begin{itemize}
  \item \textbf{VLM encoding:}
  On language-prompted frames $t\in\mathcal{T}$, the VLM processes $I_t$ and $L$ across its layers to align visual and linguistic features, producing target-grounding latent tokens that are mapped via an MLP projector into segmentation prompts for mask decoding.

  \item \textbf{Mask decoding:}
  On frames $t \in \mathcal{T}$, the decoder uses these segmentation prompts to predict initial masks $\mathbf{M}_t^0$ and confidence scores $s_t^{\mathrm{dec}}$ without memory.

  \item \textbf{Memory update:}
  Selected predictions and visual features are encoded as references into the memory bank~\cite{cheng2022xmem,ravi2025sam2}, comprising short-term memory $\mathcal{M}^{\mathrm{short}}$ for local continuity and long-term memory $\mathcal{M}^{\mathrm{long}}$ for persistent target references.
  On the remaining frames, the decoder (acting as a mask propagator) uses these stored references to propagate mask predictions across the video.
\end{itemize}

\subsection{Overview of FIRE}
\label{sec:method-overview}

In the pipeline above, only a subset of frames $\mathcal{T}$ is processed by the VLM, while the remaining frames rely on the references stored in $\mathcal{M}^{\mathrm{long}}$ for propagation.
While selecting references directly from $\mathcal{T}$ works well in exocentric videos, frequent disappearance and reappearance of the referred object in egocentric videos make this process fragile: frames in $\mathcal{T}$ where the referred object is absent yield false-positive or empty masks, whereas frames where the object is present under blur, occlusion, or abrupt view changes often produce inaccurate masks or fail to guide other frames.
Storing such low-quality references in $\mathcal{M}^{\mathrm{long}}$ propagates errors across frames and hinders recovery when the object reappears.

To select references from $\mathcal{T}$ that are both reliable and effective at test time, we propose \textbf{FIRE} (\textbf{FI}lter--\textbf{RE}fine, Fig.~\ref{fig:method}), which constructs $\mathcal{M}^{\mathrm{long}}$ in two stages:
(1)~\textbf{FIlter} (Sec.~\ref{sec:filter}) converts text-conditioned intermediate VLM features into target-presence scores through centering, PCA, and sign orientation by decoder confidence, retaining the top-$K$ candidate frames $\mathcal{C}\subset\mathcal{T}$; and
(2)~\textbf{REfine} (Sec.~\ref{sec:refine}) evaluates short-range bidirectional propagation consistency within $\mathcal{C}$ to select $k$ high-quality references into $\mathcal{M}^{\mathrm{long}}$ for full-video propagation.

\subsection{FIlter}
\label{sec:filter}

\begin{figure}[!htbp]
\centering
\includegraphics[width=\linewidth]{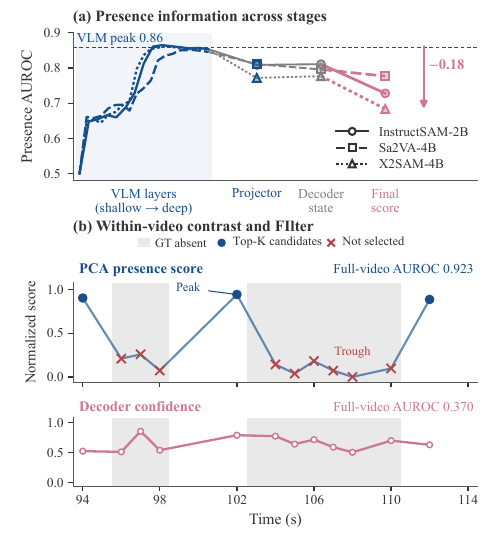}
\caption{\textbf{Target-presence cues for candidate selection.}
\textbf{(a)} Probing successive stages from VLM encoding to mask decoding shows that intermediate vision-language aligned latent features better distinguish whether the text-referred object is present (AUROC).
\textbf{(b)} In an example video, the presence score $s_t$ read from these aligned features drops when the referred object is absent, while decoder confidence $s_t^{\mathrm{dec}}$ can remain high.
Gray regions mark ground-truth target absence; blue circles and red crosses mark selected candidates and unselected frames, respectively.}
\label{fig:skip_analysis}
\end{figure}

Given the VLM-processed frames $\mathcal{T}$ and referring expression $L$, \textbf{FIlter} retains $K$ candidate frames $\mathcal{C}\subset\mathcal{T}$ likely to contain the referred object for subsequent reference refinement.

\noindent\textbf{Locating aligned latent features.}
We probe latent representations across the VLM-to-mask pipeline to locate information about whether the object referred to by $L$ is present (Fig.~\ref{fig:skip_analysis}(a)).
We find that vision-language aligned latent features in intermediate VLM layers distinguish frames with and without the referred object more accurately than decoder confidence $s_t^{\mathrm{dec}}$, reaching $0.86$ AUROC with a drop of up to $0.18$ at the decoder output.
In these layers, the referring text $L$ interacts with visual features, yielding latent representations that encode cues about the presence of the specific object described by $L$.

\noindent\textbf{Reading target presence without labels.}
At test time, we extract the vision-language aligned latent feature $\mathbf{h}_t\in\mathbb{R}^d$ from layer $\ell$ for each frame $I_t$, $t\in\mathcal{T}$, paired with the referring text $L$.
To convert their within-video variation into a score for the presence of the referred object, we subtract the video-level mean $\boldsymbol\mu$ and apply PCA to the centered features.
We retain the unit first principal component $\mathbf{u}$ and flip its sign if its projections are negatively correlated with $s_t^{\mathrm{dec}}$.
Using this oriented direction, we obtain
\begin{equation}
s_t=\mathbf{u}^{\top}(\mathbf{h}_t-\boldsymbol\mu).
\label{eq:presence-score}
\end{equation}
Figure~\ref{fig:skip_analysis}(b) illustrates how this score varies with the presence of the referred object even when decoder confidence remains high during absence.
This readout uses only the test video's features and model predictions, without labels or parameter updates; implementation details are provided in the supplementary.

\noindent\textbf{Candidate filtering.}
\textbf{FIlter} ranks frames in $\mathcal{T}$ with non-empty initial masks $\mathbf{M}_t^0$ by the oriented presence scores $s_t$ and retains the top-$K$ as the candidate set $\mathcal{C}$:
\begin{equation}
\mathcal{C} = \operatorname{Top-}K_{t \in \mathcal{T},\, \mathbf{M}_t^0 \neq \mathbf{0}}(s_t).
\label{eq:candidate-set}
\end{equation}
These candidates and their initial masks are passed to REfine to assess their suitability as propagation references.

\subsection{REfine}
\label{sec:refine}

After \textbf{FIlter}, we obtain the top-$K$ candidate frames $\mathcal{C}$ ranked by target-presence scores $s_t$, together with their initial masks.
However, as discussed in Sec.~\ref{sec:method-overview}, not all candidates in $\mathcal{C}$ are suitable as references under the rapid motion and interactions of egocentric videos: some candidates are unreliable due to inaccurate initial masks $\mathbf{M}_{c_i}^0$ under motion blur or hand occlusion, while others are ineffective because their views or appearances differ too much from other frames to provide useful cross-frame guidance.
Given $\mathcal{C}$ and their initial masks, \textbf{REfine} aims to select $k < K$ high-quality references that are both accurate and effective for guiding other frames to construct $\mathcal{M}^{\mathrm{long}}$.

\noindent Our intuition is that since references serve to guide segmentation during cross-frame propagation, high-quality references should yield consistent segmentation predictions across frames.
In egocentric videos, however, frequent target disappearance, abrupt viewpoint changes, and motion blur make reliable propagation over long temporal spans difficult.
We therefore assess this consistency within local temporal windows.
Specifically, candidates with accurate masks and effective cross-frame guidance are expected to produce consistent predictions when independently propagated forward and backward onto shared frames.
We use this agreement as a practical proxy for reference quality.

\noindent\textbf{Bidirectional propagation and reference selection.}\par
\noindent Based on this intuition, each candidate $c_i \in \mathcal{C}$ independently seeds a short-range bidirectional propagation from its initial mask $\mathbf{M}_{c_i}^0$ over a local window $\mathcal{W}(c_i) = [c_i - \Delta_{\mathrm{bwd}}, \, c_i + \Delta_{\mathrm{fwd}}]$ using the frozen mask propagator without VLM prompting, yielding propagated masks $\{\tilde{\mathbf{M}}_{c_i \to t}\}_{t \in \mathcal{W}(c_i)}$ (Fig.~\ref{fig:method}, \textbf{REfine}).
We then compute the propagation consistency score $S_{\mathrm{cons}}(c_i)$ for each candidate $c_i$ by averaging the mask IoU between its propagated masks and those of all other overlapping candidates $c_j \in \mathcal{N}(c_i)$ on their shared frames $\Omega_{ij} = \mathcal{W}(c_i) \cap \mathcal{W}(c_j)$:
\begin{equation}
\begin{aligned}
S_{\mathrm{cons}}(c_i)
&= \frac{1}{|\mathcal{N}(c_i)|}
   \sum_{c_j \in \mathcal{N}(c_i)} \frac{1}{|\Omega_{ij}|} \\
&\quad {}\times \sum_{t \in \Omega_{ij}}
   \operatorname{IoU}\bigl(\tilde{\mathbf{M}}_{c_i \to t},
   \tilde{\mathbf{M}}_{c_j \to t}\bigr).
\end{aligned}
\label{eq:consensus}
\end{equation}
Finally, \textbf{REfine} writes the top-$k$ candidates with the highest consistency scores $S_{\mathrm{cons}}(c_i)$ into long-term memory $\mathcal{M}^{\mathrm{long}}$, which, together with online short-term memory $\mathcal{M}^{\mathrm{short}}$, guides the frozen propagator during full-video propagation to produce the final masks $\{\hat{\mathbf{M}}_t\}_{t=1}^T$.

\section{Experiments}
\label{sec:experiments}
\raggedbottom
\begin{table*}[!tp]
\centering
\caption{\textbf{Results on EgoMask~\cite{liang2025egomask}.}
FT denotes fine-tuning on EgoMask-Train.
Each (\textbf{+ Our}) variant directly adapts a frozen backbone that has not been fine-tuned on egocentric data.
FIlter ranks candidate frames by latent-feature presence scores, and REfine selects references using bidirectional propagation consistency.}
\label{tab:comparison}
\footnotesize
\setlength{\tabcolsep}{2.5pt}
\adjustbox{max width=\linewidth}{
\begin{tabular}{l|*{2}{cccc@{\,}c|}cccc@{\,}c}
\toprule
\multirow{2}{*}{\textbf{Method}} & \multicolumn{5}{c}{\textbf{Short}} & \multicolumn{5}{c}{\textbf{Medium}} & \multicolumn{5}{c}{\textbf{Long}} \\
\cmidrule(lr){2-6}\cmidrule(lr){7-11}\cmidrule(lr){12-16}
 & $T_{\mathrm{recall}}$ & $\mathrm{IoU}_{\mathrm{all}}$ & $\mathrm{IoU}_{\mathrm{gold}}$ & \multicolumn{2}{c}{$\mathrm{IoU}_{\mathrm{gold\_pred}}$} & $T_{\mathrm{recall}}$ & $\mathrm{IoU}_{\mathrm{all}}$ & $\mathrm{IoU}_{\mathrm{gold}}$ & \multicolumn{2}{c}{$\mathrm{IoU}_{\mathrm{gold\_pred}}$} & $T_{\mathrm{recall}}$ & $\mathrm{IoU}_{\mathrm{all}}$ & $\mathrm{IoU}_{\mathrm{gold}}$ & \multicolumn{2}{c}{$\mathrm{IoU}_{\mathrm{gold\_pred}}$} \\
\midrule
Grounded-SAM2~\cite{ren2024groundedsam} & 91.31 & 54.75 & 51.00 & 49.95 &  & 65.85 & 54.35 & 28.23 & 25.73 &  & 61.44 & 61.54 & 27.36 & 24.80 &  \\
\addlinespace[2pt]
Sa2VA-26B~\cite{yuan2026sa2va} & 70.08 & 48.23 & 39.20 & 37.30 &  & 44.15 & 73.06 & 28.83 & 25.83 &  & 28.53 & 72.01 & 15.45 & 12.96 &  \\
Sa2VA-4B~\cite{yuan2026sa2va} & 69.33 & 40.41 & 31.01 & 29.00 &  & 36.83 & 66.10 & 18.68 & 17.02 &  & 21.55 & 68.67 & 8.68 & 8.11 &  \\
Sa2VA-4B~\cite{yuan2026sa2va} (+FT) & 72.62 & 41.70 & 32.92 & 30.97 &  & 39.27 & 67.42 & 20.12 & 18.52 &  & 21.60 & 69.50 & 9.14 & 8.24 &  \\
\addlinespace[2pt]
VideoLISA-3.8B~\cite{bai2024videolisa} & 98.37 & 18.14 & 20.94 & 17.85 &  & 96.99 & 9.28 & 11.87 & 6.48 &  & 96.13 & 8.48 & 12.11 & 5.15 &  \\
VideoLISA-3.8B~\cite{bai2024videolisa} (+FT) & 97.95 & 23.98 & 27.33 & 23.36 &  & 95.52 & 14.05 & 17.28 & 9.98 &  & 95.33 & 12.03 & 14.82 & 7.16 &  \\
\midrule\midrule
InstructSAM-2B~\cite{yuan2026instructsam} (video) & 81.68 & 56.17 & 48.93 & 47.78 &  & 83.02 & 74.66 & 48.30 & 43.48 &  & 57.21 & 68.31 & 25.47 & 22.68 &  \\
InstructSAM-2B (single seed) & 85.17 & 58.09 & 52.24 & 50.71 &  & 78.84 & 72.02 & 51.48 & 46.45 &  & 76.59 & 79.17 & 50.38 & 44.74 &  \\
\rowcolor{lightgray} \textbf{InstructSAM-2B + Ours} & \textbf{88.30} & \textbf{60.44} & \textbf{56.70} & \textbf{54.13} & {\scriptsize\textcolor{darkred}{(+6.35)}} & \textbf{83.46} & \textbf{79.54} & \textbf{55.87} & \textbf{51.56} & {\scriptsize\textcolor{darkred}{(+8.08)}} & \textbf{87.21} & \textbf{85.18} & \textbf{59.94} & \textbf{54.57} & {\scriptsize\textcolor{darkred}{(+31.89)}} \\
\midrule
Sa2VA-4B~\cite{yuan2026sa2va} (video) & 69.41 & 40.26 & 31.03 & 29.07 &  & 38.31 & 66.66 & 20.04 & 18.01 &  & 21.65 & 68.70 & 9.12 & 8.32 &  \\
Sa2VA-4B (single seed) & 73.92 & 41.73 & 32.15 & 31.39 &  & 55.58 & 69.34 & 30.93 & 30.45 &  & 45.14 & 70.11 & 22.37 & 21.50 &  \\
\rowcolor{lightgray} \textbf{Sa2VA-4B + Ours} & \textbf{94.04} & \textbf{54.78} & \textbf{49.65} & \textbf{47.72} & {\scriptsize\textcolor{darkred}{(+18.65)}} & \textbf{66.54} & \textbf{72.37} & \textbf{40.14} & \textbf{37.37} & {\scriptsize\textcolor{darkred}{(+19.36)}} & \textbf{59.06} & \textbf{76.98} & \textbf{38.23} & \textbf{35.82} & {\scriptsize\textcolor{darkred}{(+27.50)}} \\
\midrule
X2SAM-4B~\cite{wang2026x2sam} (video) & \textbf{94.37} & 33.75 & 36.61 & 31.24 &  & \textbf{92.01} & 44.34 & 40.13 & 20.72 &  & \textbf{89.72} & 42.26 & 36.45 & 15.14 &  \\
\rowcolor{lightgray} \textbf{X2SAM-4B + Ours} & 87.61 & \textbf{38.06} & \textbf{43.40} & \textbf{35.81} & {\scriptsize\textcolor{darkred}{(+4.57)}} & 86.86 & \textbf{49.72} & \textbf{46.72} & \textbf{26.05} & {\scriptsize\textcolor{darkred}{(+5.33)}} & 86.67 & \textbf{54.73} & \textbf{45.60} & \textbf{22.46} & {\scriptsize\textcolor{darkred}{(+7.32)}} \\
\bottomrule
\end{tabular}
}
\end{table*}

\subsection{Experimental Setup}
\label{sec:exp-setup}

\noindent\textbf{Datasets.}
We evaluate our framework on three complementary benchmarks:
(1)~EgoMask~\cite{liang2025egomask} provides pixel-level egocentric grounding annotations for 700 referring expressions across 315 videos, grouped into Short, Medium, and Long splits with increasing disappearance frequency.
(2)~Long-RVOS~\cite{liang2025longrvos} contains 2,193 long videos covering both egocentric and exocentric views under static, dynamic, and hybrid expressions.
(3)~ActionVOS~\cite{ouyang2024actionvos} on EPIC-KITCHENS VISOR~\cite{darkhalil2022visor} evaluates action-conditioned segmentation on 294 validation clips, with around six annotated frames per clip. It requires masks only on objects actively manipulated by hands and empty predictions on visible inactive objects.

\noindent\textbf{Evaluation Metrics.}
On EgoMask~\cite{liang2025egomask}, we evaluate temporal grounding with temporal recall ($T_{\mathrm{recall}}$) and segmentation quality with $\mathrm{IoU}_{\mathrm{all}}$, $\mathrm{IoU}_{\mathrm{gold}}$, and $\mathrm{IoU}_{\mathrm{gold\_pred}}$.
On Long-RVOS~\cite{liang2025longrvos}, we report region-and-boundary quality ($\mathcal{J}\&\mathcal{F}$), temporal IoU (tIoU), and spatiotemporal IoU (vIoU).
On ActionVOS/VISOR~\cite{ouyang2024actionvos}, we follow the official protocol~\cite{liu2023gres} to report $\mathrm{mIoU}^{+}$ on active targets, $\mathrm{mIoU}^{-}$ on inactive objects, generalized IoU ($\mathrm{gIoU}$), and presence accuracy ($\mathrm{Acc}$).
Lower $\mathrm{mIoU}^{-}$ values indicate fewer false positives.
All metrics are reported as percentages.

\noindent\textbf{Baselines.}
We apply FIRE to InstructSAM-2B~\cite{yuan2026instructsam}, Sa2VA-4B~\cite{yuan2026sa2va}, ReferMo~\cite{liang2025longrvos}, and X2SAM-4B~\cite{wang2026x2sam}, relying strictly on their native components.
Specifically, InstructSAM-2B is extended to video via SAM3's native tracker and memory~\cite{sam3}.
On EgoMask, we additionally include a single-seed baseline for InstructSAM-2B and Sa2VA-4B, which propagates from the frame with the highest decoder score $s_t^{\mathrm{dec}}$ without further memory writes.
This baseline evaluates the benefits of FIRE's multiple selected references over propagation from a single high-confidence frame.
For X2SAM-4B, which segments videos in 8-frame chunks via a Mask2Former-style decoder~\cite{mask2former} rather than SAM-style mask propagation, we apply FIlter only.

\noindent\textbf{Implementation Details.}
Across all benchmarks, FIRE operates at test time without annotations or parameter updates.
FIlter extracts text-conditioned latent features $\mathbf{h}_t$ from intermediate VLM layer $\ell=24$, centers them within each video, and projects them onto their first principal component.
After sign orientation using $s_t^{\mathrm{dec}}$ (Eq.~\ref{eq:presence-score}), it retains the top-$K$ candidates with $K=8$.
In REfine, we run short-range bidirectional propagation ($\Delta_{\mathrm{bwd}}=20, \Delta_{\mathrm{fwd}}=40$) and select $k=3$ long-term references based on propagation consistency.
More details are provided in the supplementary.

\subsection{Main Results}
\label{sec:main-results}

\noindent\textbf{Main comparison on egocentric videos.}
Table~\ref{tab:comparison} evaluates RVOS performance on EgoMask~\cite{liang2025egomask} across Short, Medium, and Long splits under increasing frequencies of target disappearance and reappearance.
While native video baselines perform reasonably well on Short clips, they degrade sharply on Medium and Long videos as visibility transitions accumulate.
Without verifying target's presence, RVOS models either predict foreground masks indiscriminately on nearly every frame (e.g., VideoLISA, resulting in artificially inflated $T_{\mathrm{recall}}$ alongside poor $\mathrm{IoU}_{\mathrm{gold\_pred}}$) or continuously update memory with absent-frame false positives and degraded transition masks that progressively corrupt temporal references.
Propagating from a single high-confidence frame (\emph{single-seed}) avoids continuous memory corruption and already brings substantial gains on Long videos; however, a single reference view cannot cover the large appearance and viewpoint changes across long egocentric trajectories.
By excluding target-absent frames with FIlter and selecting multiple mutually consistent references with REfine, FIRE consistently outperforms both native and single-seed baselines across all splits, achieving its largest gains on the Long split ($+31.89\%$ and $+27.50\%$ in $\mathrm{IoU}_{\mathrm{gold\_pred}}$ on InstructSAM-2B and Sa2VA-4B) where visibility transitions are most frequent.

\begin{table}[t]
\centering
\caption{\textbf{Results on Long-RVOS~\cite{liang2025longrvos}}.
Each adaptation uses its backbone's native components (SAM2.1-L in ReferMo, built-in SAM3 tracker in InstructSAM, and SAM2 in Sa2VA-4B).
Parentheses show $\mathcal{J}\&\mathcal{F}$ gains over the corresponding baseline.}
\label{tab:long-rvos}
\footnotesize
\setlength{\tabcolsep}{3pt}
\begin{tabularx}{\linewidth}{@{}Xrrr@{}}
\toprule
Method & $\mathcal{J}\&\mathcal{F}\uparrow$ & tIoU $\uparrow$ & vIoU $\uparrow$ \\
\midrule
SOC~\cite{luo2023soc} & 38.6 & 72.3 & 33.5 \\
MUTR~\cite{yan2024mutr} & 42.2 & 72.8 & 38.2 \\
ReferDINO~\cite{liang2025referdino} & 48.4 & 73.5 & 43.9 \\
VideoLISA~\cite{bai2024videolisa} & 14.0 & 69.0 & 8.1 \\
GLUS~\cite{lin2025glus} & 25.7 & 61.6 & 22.0 \\
SAMWISE~\cite{cuttano2025samwise} & 40.9 & 66.6 & 31.1 \\
RGA3~\cite{wang2025rga3} & 22.5 & 60.0 & 17.5 \\
ReferMo~\cite{liang2025longrvos} & 52.9 & 73.6 & 45.2 \\
\midrule
ReferMo~\cite{liang2025longrvos} & 52.85 & 73.55 & 45.18 \\
\rowcolor{lightgray} \quad \textbf{+ Ours} & \textbf{60.36} {\scriptsize\textcolor{darkred}{(+7.51)}} & \textbf{78.26} & \textbf{52.35} \\
\midrule
InstructSAM~\cite{yuan2026instructsam} & 56.62 & 76.62 & 48.50 \\
\rowcolor{lightgray} \quad \textbf{+ Ours} & \textbf{63.36} {\scriptsize\textcolor{darkred}{(+6.75)}} & \textbf{80.41} & \textbf{56.73} \\
\midrule
Sa2VA-4B~\cite{yuan2026sa2va} & 54.17 & 70.78 & 43.03 \\
\rowcolor{lightgray} \quad \textbf{+ Ours} & \textbf{63.75} {\scriptsize\textcolor{darkred}{(+9.59)}} & \textbf{78.93} & \textbf{55.25} \\
\bottomrule
\end{tabularx}
\end{table}

\noindent\textbf{Generalization to long videos.}
Table~\ref{tab:long-rvos} evaluates whether FIRE generalizes to broader long-form videos on Long-RVOS~\cite{liang2025longrvos}, covering both egocentric and exocentric views under static, dynamic, and hybrid expressions.
Using the same hyperparameters without fine-tuning, FIRE consistently improves spatial boundary quality ($\mathcal{J}\&\mathcal{F}$), temporal localization (tIoU), and spatiotemporal consistency (vIoU) across all three backbones.
Notably, frozen VLM pipelines (InstructSAM-2B and Sa2VA-4B) equipped with FIRE surpass all prior supervised methods in Table~\ref{tab:long-rvos}, while the supervised state-of-the-art ReferMo~\cite{liang2025longrvos} also gains $+7.51\%$ in $\mathcal{J}\&\mathcal{F}$.
These results indicate that pretrained VLMs already possess strong frame-level grounding capabilities, and that unverified reference selection in memory propagation is a shared bottleneck across long videos.

\begin{figure*}[!t]
\centering
\includegraphics[width=\textwidth]{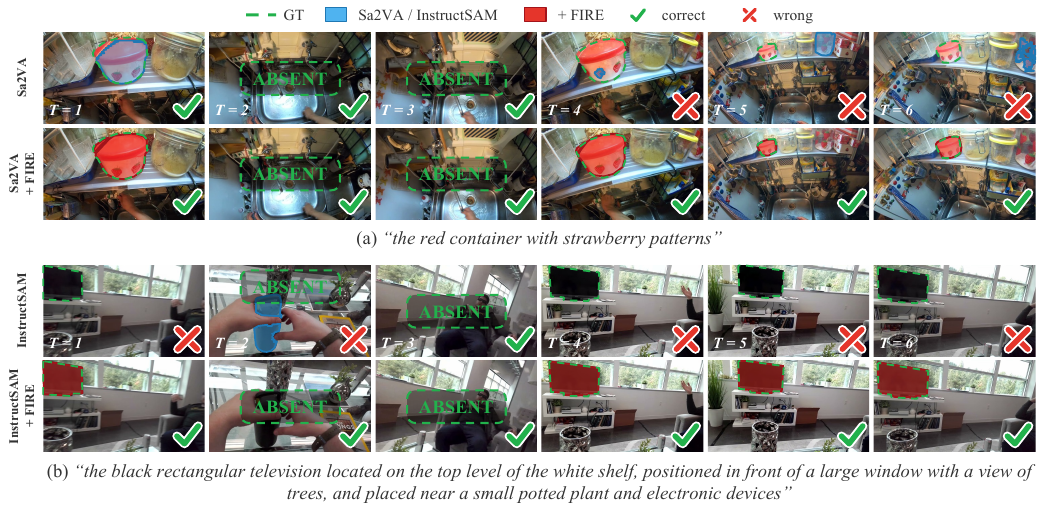}
\caption{\textbf{Qualitative comparison on egocentric videos.}
Panels (a) and (b) compare Sa2VA and InstructSAM, respectively, with and without FIRE.
Each sequence shows six sampled time points ($T=1,\ldots,6$), with the target absent at $T=2,3$ and visible again at $T=4$--$6$.
Green dashed contours indicate ground truth (GT); blue and red masks show baseline and FIRE predictions, respectively.}
\label{fig:qualitative-results}
\end{figure*}

\begin{table}[!htbp]
\centering
\caption{\textbf{Results on ActionVOS/VISOR (\%)}.
ActionVOS~\cite{ouyang2024actionvos} extends conventional RVOS with an action
prompt to segment only active objects involved in the described action.
Inactive objects should receive empty masks, even when visible in the video.}
\label{tab:actionvos}
\footnotesize
\setlength{\tabcolsep}{3pt}
\begin{tabularx}{\linewidth}{@{}Xrrrr@{}}
\toprule
Method & mIoU$^+\uparrow$ & mIoU$^-\downarrow$ & gIoU$\uparrow$ & Acc$\uparrow$ \\
\midrule
ReferFormer~\cite{wu2022referformer} & 59.9 & 30.5 & 55.3 & 58.6 \\
ReferFormer+~\cite{liu2025ceres} & 58.2 & 14.3 & 63.1 & 67.6 \\
ActionVOS~\cite{ouyang2024actionvos} & 59.9 & 16.3 & 69.9 & 73.4 \\
CERES~\cite{liu2025ceres} & 64.0 & 15.3 & 72.4 & 76.3 \\
\midrule
InstructSAM-2B~\cite{yuan2026instructsam} & \textbf{42.5} & 38.3 & 37.9 & 58.6 \\
\rowcolor{lightgray} \quad \textbf{+ Ours} & 33.0 & \textbf{2.6} & \textbf{59.5} & \textbf{75.6} \\
\midrule
Sa2VA-4B~\cite{yuan2026sa2va} & \textbf{45.3} & 30.6 & 37.4 & 61.9 \\
\rowcolor{lightgray} \quad \textbf{+ Ours} & 37.7 & \textbf{2.8} & \textbf{60.8} & \textbf{79.4} \\
\midrule
X2SAM~\cite{wang2026x2sam} & \textbf{37.9} & 35.0 & 25.5 & 53.5 \\
\rowcolor{lightgray} \quad \textbf{+ Ours} & 29.1 & \textbf{2.4} & \textbf{55.7} & \textbf{77.7} \\
\bottomrule
\end{tabularx}
\end{table}

\noindent\textbf{Action-conditioned segmentation (ActionVOS/VISOR).}
\label{sec:actionvos}
ActionVOS/VISOR~\cite{ouyang2024actionvos,darkhalil2022visor} extends conventional RVOS with action prompts, requiring models to segment only objects actively involved in an ongoing action while predicting empty masks for visible but inactive objects.
Because target absence here is defined semantically by action participation rather than physical visibility, Table~\ref{tab:actionvos} evaluates FIRE with the action description included in $L$, so that candidate ranking uses presence scores derived from action-conditioned intermediate VLM features.
Native zero-shot VLM baselines suffer from severe false positives on visible inactive objects (high $\mathrm{mIoU}^{-}$).
While the VLM attends to both the object and the action description, the downstream mask decoder responds primarily to object nouns and segments visible objects regardless of whether they are being manipulated.
Selecting candidates with these presence scores reduces $\mathrm{mIoU}^{-}$ by an order of magnitude across all backbones, surpassing even supervised specialists (ActionVOS and CERES) in false-positive suppression.
Although candidate selection trades off some active-target segmentation quality ($\mathrm{mIoU}^{+}$), reducing inactive-object false positives yields substantial net gains in overall $\mathrm{gIoU}$ and presence accuracy ($\mathrm{Acc}$).

\noindent\textbf{Qualitative results.}
Figure~\ref{fig:qualitative-results} compares baseline predictions with FIRE on two egocentric sequences.
In (a), Sa2VA segments the red container with strawberry patterns at $T=1$ and predicts empty masks during target absence ($T=2,3$), but produces incomplete or wrong-object masks after target reoccurrence ($T=4$--$6$).
FIRE recovers the container across these sampled frames.
In (b), InstructSAM misses the television when it is visible and predicts a false-positive mask on the held object while the television is absent ($T=2$).
With FIRE, the model suppresses this false positive and segments the television at $T=1$ and $T=4$--$6$.

\subsection{Ablation Study and Analysis}
\label{sec:ablation}

\begin{figure}[!tbp]
\centering
\includegraphics[width=\linewidth]{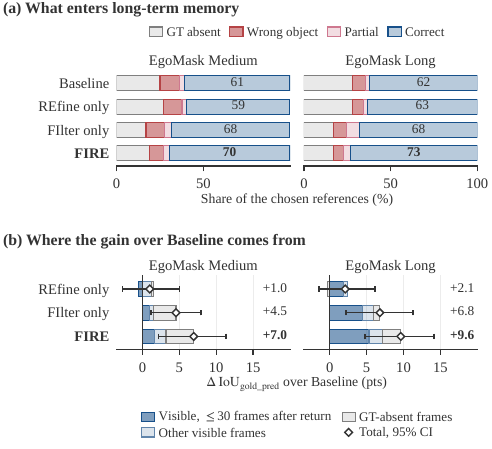}
\caption{Reference selection and segmentation gains on EgoMask Medium and Long. (a) Quality of selected long-term references in $\mathcal{M}^{\mathrm{long}}$. (b) Contributions to the $\mathrm{IoU}_{\mathrm{gold\_pred}}$ gain over the baseline from visible frames within $30$ frames after target return, other visible frames, and target-absent frames. Diamonds indicate total gains with $95\%$ confidence intervals.}
\label{fig:ablation-mechanism}
\end{figure}

\noindent\textbf{Module contributions.}
We first assess the contributions of FIlter and REfine with $k=3$ references on EgoMask Medium and Long (Table~\ref{tab:ablation}, Block A).
The baseline and FIlter only directly select the top-$3$ by decoder confidence $s_t^{\mathrm{dec}}$ and the oriented PCA presence score $s_t$ (Eq.~\ref{eq:presence-score}), respectively.
REfine only ranks candidates by decoder confidence before selecting references by propagation consistency.
FIlter improves $\mathrm{IoU}_{\mathrm{gold\_pred}}$ by $4.55$ and $6.79$ points over the baseline, while REfine alone yields smaller gains.
Adding REfine to FIlter yields another $2.40$ and $2.84$ points.
Figure~\ref{fig:ablation-mechanism}(a) examines the corresponding reference quality: FIlter reduces references from target-absent frames, and FIRE achieves the highest proportion of correct references.

\begin{table}[!htbp]
\centering
\caption{\textbf{Ablation studies on EgoMask.}
We report $\mathrm{IoU}_{\mathrm{gold\_pred}}$ using frozen InstructSAM-2B~\cite{yuan2026instructsam}, its native SAM3 propagator, and $k{=}3$ long-term references.
\textbf{(A)} Contributions of FIlter (\textbf{F}, Sec.~\ref{sec:filter}) and REfine (\textbf{R}, Sec.~\ref{sec:refine}).
\textbf{(B)} Reference selection with FIlter enabled and $K{=}8$ candidates.
Random selection reports mean$\pm$std over three seeds.}
\label{tab:ablation}
\footnotesize
\setlength{\tabcolsep}{3pt}
\renewcommand{\arraystretch}{1.15}
\definecolor{ablationgreen}{RGB}{126,168,145}
\definecolor{ablationred}{RGB}{201,145,145}
\newcommand{\ablationon}{\textcolor{ablationgreen}{\ding{51}}}
\newcommand{\ablationoff}{\textcolor{ablationred}{\ding{55}}}
\newcommand{\ablationstd}[1]{{\scriptsize\textcolor{black!65}{$\,\pm\,#1$}}}
\begin{tabularx}{\linewidth}{@{\hspace{3pt}}Xcc>{\centering\arraybackslash}p{.175\linewidth}>{\centering\arraybackslash}p{.175\linewidth}@{\hspace{3pt}}}
\toprule
\textbf{Configuration} & \textbf{F} & \textbf{R} & \textbf{Medium} $\uparrow$ & \textbf{Long} $\uparrow$ \\
\midrule
\multicolumn{5}{@{\hspace{3pt}}l@{}}{\textbf{A. Module contributions}} \\[1pt]
Baseline & \ablationoff & \ablationoff & 44.61 & 44.94 \\
FIlter only & \ablationon & \ablationoff & 49.16 & 51.73 \\
REfine only & \ablationoff & \ablationon & 45.61 & 47.04 \\
\rowcolor{lightgray} \textbf{FIRE} (FIlter + REfine) & \ablationon & \ablationon & \textbf{51.56} & \textbf{54.57} \\
\midrule
\multicolumn{5}{@{\hspace{3pt}}l@{}}{\textbf{B. Reference selection in REfine}} \\[1pt]
\multicolumn{3}{@{\hspace{3pt}}l}{Random selection} & 45.15\ablationstd{0.49} & 49.43\ablationstd{1.35} \\
\multicolumn{3}{@{\hspace{3pt}}l}{Decoder confidence ($s_t^{\mathrm{dec}}$)} & 48.10 & 51.58 \\
\multicolumn{3}{@{\hspace{3pt}}l}{VLM presence score ($s_t$)} & 49.16 & 51.73 \\
\rowcolor{lightgray} \multicolumn{3}{@{\hspace{3pt}}l}{\textbf{Propagation consistency} ($S_{\mathrm{cons}}$, Ours)} & \textbf{51.56} & \textbf{54.57} \\
\bottomrule
\end{tabularx}
\end{table}

\begin{figure}[!tbp]
\centering
\includegraphics[width=\linewidth]{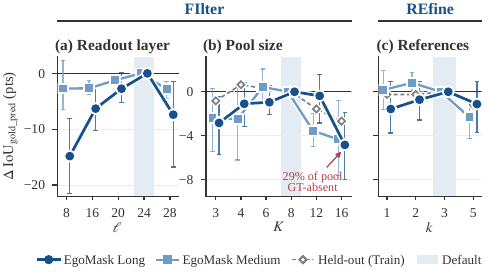}
\caption{Design choices in FIlter and REfine on EgoMask Medium and Long: (a) intermediate VLM layer $\ell$ used to compute PCA-based target-presence scores, (b) candidate pool size $K$ in FIlter, and (c) reference count $k$ in REfine. Changes in $\mathrm{IoU}_{\mathrm{gold\_pred}}$ are relative to the default setting ($\ell=24$, $K=8$, $k=3$), marked by blue shading. Gray dashed curves denote a held-out EgoMask-Train subset.}
\label{fig:sensitivity-main}
\end{figure}

\noindent\textbf{Reference selection.}
To evaluate reference selection after FIlter, Table~\ref{tab:ablation} (Block B) compares propagation consistency with random selection, decoder confidence, and presence score, using the same $K=8$ candidates selected by the oriented PCA scores and $k=3$ references.
Propagation consistency performs best on both splits, exceeding decoder confidence by $3.46$ and $2.99$ points and also improving over selection by presence score alone.

\noindent\textbf{Target absence and reappearance.}
We then examine whether these gains address target absence and reappearance (Fig.~\ref{fig:ablation-mechanism}b).
FIRE improves predictions during target absence, within $30$ frames after target return, and on other visible frames, addressing the two failure modes in Fig.~\ref{fig:motivation}.

\begin{samepage}
\noindent\textbf{Hyperparameter sensitivity.}
Finally, we examine the VLM layer $\ell$ for latent feature extraction and the candidate and reference counts $K$ and $k$, with defaults chosen on a held-out EgoMask-Train subset.
Performance peaks at $\ell=24$ (Fig.~\ref{fig:sensitivity-main}a), consistent with the presence analysis in Fig.~\ref{fig:skip_analysis}(a).
At $K=12$, Medium performance declines; at $K=16$, both splits decline (Fig.~\ref{fig:sensitivity-main}b).
Increasing $k$ to $5$ also reduces performance (Fig.~\ref{fig:sensitivity-main}c), so more candidates or references do not necessarily help.
\par
\end{samepage}

\noindent\textbf{Limitations.}
Although FIRE requires no parameter updates, reference evaluation adds extra propagation during inference.
We analyze the cost--accuracy trade-off with shorter windows in the supplementary material.
Future work includes improving efficiency and adapting FIRE to streaming videos.

\begin{samepage}
\section{Conclusion}
\label{sec:conclusion}
In this paper, we found that the performance degradation of RVOS models from exocentric to egocentric videos largely stems from differences in temporal patterns between the two settings: target objects disappear and reappear much more frequently in egocentric videos than in exocentric videos, leading to false-positive predictions during target absence and inaccurate segmentation upon reappearance. Recognizing that these challenges can be mitigated by selecting references that are both reliable and effective, we proposed FIRE (FIlter–REfine), which filters out likely absent frames and refines the remaining candidates to identify high-quality references. Extensive experiments across EgoMask, Long-RVOS, and ActionVOS/VISOR demonstrate consistent and substantial improvements across diverse RVOS backbones without parameter updates.\end{samepage}

\clearpage
{\small\bibliographystyle{ieeenat_fullname}\bibliography{main}}

@inproceedings{bai2024videolisa,
  author = {Bai, Zechen and He, Tong and Mei, Haiyang and Wang, Pichao and Gao, Ziteng and Chen, Joya and Liu, Lei and Zhang, Zheng and Shou, Mike Zheng},
  booktitle = {Advances in Neural Information Processing Systems},
  doi = {10.52202/079017-0219},
  pages = {6833--6859},
  publisher = {Curran Associates, Inc.},
  title = {{One Token to Seg Them All: Language Instructed Reasoning Segmentation in Videos}},
  url = {https://proceedings.neurips.cc/paper_files/paper/2024/file/0cf3e7eefb9d643e93e16ff1d94090a7-Paper-Conference.pdf},
  volume = {37},
  year = {2024},
}

@misc{sam3,
      title={SAM 3: Segment Anything with Concepts}, 
      author={Nicolas Carion and Laura Gustafson and Yuan-Ting Hu and Shoubhik Debnath and Ronghang Hu and Didac Suris and Chaitanya Ryali and Kalyan Vasudev Alwala and Haitham Khedr and Andrew Huang and Jie Lei and Tengyu Ma and Baishan Guo and Arpit Kalla and Markus Marks and Joseph Greer and Meng Wang and Peize Sun and Roman Rädle and Triantafyllos Afouras and Effrosyni Mavroudi and Katherine Xu and Tsung-Han Wu and Yu Zhou and Liliane Momeni and Rishi Hazra and Shuangrui Ding and Sagar Vaze and Francois Porcher and Feng Li and Siyuan Li and Aishwarya Kamath and Ho Kei Cheng and Piotr Dollár and Nikhila Ravi and Kate Saenko and Pengchuan Zhang and Christoph Feichtenhofer},
      year={2026},
      eprint={2511.16719},
      archivePrefix={arXiv},
      primaryClass={cs.CV},
      url={https://arxiv.org/abs/2511.16719}, 
}

@inproceedings{mask2former,
  author = {Cheng, Bowen and Misra, Ishan and Schwing, Alexander G. and Kirillov, Alexander and Girdhar, Rohit},
  title = {{Masked-Attention Mask Transformer for Universal Image Segmentation}},
  booktitle = {Proceedings of the IEEE/CVF Conference on Computer Vision and Pattern Recognition (CVPR)},
  year = {2022},
  month = {June},
  pages = {1290--1299},
  url = {https://openaccess.thecvf.com/content/CVPR2022/html/Cheng_Masked-Attention_Mask_Transformer_for_Universal_Image_Segmentation_CVPR_2022_paper.html},
}

@inproceedings{ding2023mevis,
  author = {Ding, Henghui and Liu, Chang and He, Shuting and Jiang, Xudong and Loy, Chen Change},
  title = {{MeViS: A Large-scale Benchmark for Video Segmentation with Motion Expressions}},
  booktitle = {Proceedings of the IEEE/CVF International Conference on Computer Vision (ICCV)},
  month = {October},
  year = {2023},
  pages = {2694--2703},
  url = {https://openaccess.thecvf.com/content/ICCV2023/html/Ding_MeViS_A_Large-scale_Benchmark_for_Video_Segmentation_with_Motion_Expressions_ICCV_2023_paper.html},
}

@inproceedings{khoreva2019refdavis,
  author = {Khoreva, Anna and Rohrbach, Anna and Schiele, Bernt},
  title = {{Video Object Segmentation with Language Referring Expressions}},
  booktitle = {Computer Vision -- ACCV 2018},
  year = {2019},
  pages = {123--141},
  doi = {10.1007/978-3-030-20870-7_8},
  publisher = {Springer},
  url = {https://doi.org/10.1007/978-3-030-20870-7_8},
}

@inproceedings{kirillov2023sam,
  author = {Kirillov, Alexander and Mintun, Eric and Ravi, Nikhila and Mao, Hanzi and Rolland, Chloe and Gustafson, Laura and Xiao, Tete and Whitehead, Spencer and Berg, Alexander C. and Lo, Wan-Yen and Dollar, Piotr and Girshick, Ross},
  title = {{Segment Anything}},
  booktitle = {Proceedings of the IEEE/CVF International Conference on Computer Vision (ICCV)},
  month = {October},
  year = {2023},
  pages = {4015--4026},
  url = {https://openaccess.thecvf.com/content/ICCV2023/html/Kirillov_Segment_Anything_ICCV_2023_paper.html},
}

@inproceedings{liang2025egomask,
  author = {Liang, Shuo and Zhong, Yiwu and Hu, Zi-Yuan and Tao, Yeyao and Wang, Liwei},
  title = {{Fine-grained Spatiotemporal Grounding on Egocentric Videos}},
  booktitle = {Proceedings of the IEEE/CVF International Conference on Computer Vision (ICCV)},
  month = {October},
  year = {2025},
  pages = {9385--9395},
  url = {https://openaccess.thecvf.com/content/ICCV2025/html/Liang_Fine-grained_Spatiotemporal_Grounding_on_Egocentric_Videos_ICCV_2025_paper.html},
}

@misc{exoego4d,
      title={Ego-Exo4D: Understanding Skilled Human Activity from First- and Third-Person Perspectives}, 
      author={Kristen Grauman and Andrew Westbury and Lorenzo Torresani and Kris Kitani and Jitendra Malik and Triantafyllos Afouras and Kumar Ashutosh and Vijay Baiyya and Siddhant Bansal and Bikram Boote and Eugene Byrne and Zach Chavis and Joya Chen and Feng Cheng and Fu-Jen Chu and Sean Crane and Avijit Dasgupta and Jing Dong and Maria Escobar and Cristhian Forigua and Abrham Gebreselasie and Sanjay Haresh and Jing Huang and Md Mohaiminul Islam and Suyog Jain and Rawal Khirodkar and Devansh Kukreja and Kevin J Liang and Jia-Wei Liu and Sagnik Majumder and Yongsen Mao and Miguel Martin and Effrosyni Mavroudi and Tushar Nagarajan and Francesco Ragusa and Santhosh Kumar Ramakrishnan and Luigi Seminara and Arjun Somayazulu and Yale Song and Shan Su and Zihui Xue and Edward Zhang and Jinxu Zhang and Angela Castillo and Changan Chen and Xinzhu Fu and Ryosuke Furuta and Cristina Gonzalez and Prince Gupta and Jiabo Hu and Yifei Huang and Yiming Huang and Weslie Khoo and Anush Kumar and Robert Kuo and Sach Lakhavani and Miao Liu and Mi Luo and Zhengyi Luo and Brighid Meredith and Austin Miller and Oluwatumininu Oguntola and Xiaqing Pan and Penny Peng and Shraman Pramanick and Merey Ramazanova and Fiona Ryan and Wei Shan and Kiran Somasundaram and Chenan Song and Audrey Southerland and Masatoshi Tateno and Huiyu Wang and Yuchen Wang and Takuma Yagi and Mingfei Yan and Xitong Yang and Zecheng Yu and Shengxin Cindy Zha and Chen Zhao and Ziwei Zhao and Zhifan Zhu and Jeff Zhuo and Pablo Arbelaez and Gedas Bertasius and David Crandall and Dima Damen and Jakob Engel and Giovanni Maria Farinella and Antonino Furnari and Bernard Ghanem and Judy Hoffman and C. V. Jawahar and Richard Newcombe and Hyun Soo Park and James M. Rehg and Yoichi Sato and Manolis Savva and Jianbo Shi and Mike Zheng Shou and Michael Wray},
      year={2024},
      eprint={2311.18259},
      archivePrefix={arXiv},
      primaryClass={cs.CV},
      url={https://arxiv.org/abs/2311.18259}, 
}

@inproceedings{liang2025referdino,
  author = {Liang, Tianming and Lin, Kun-Yu and Tan, Chaolei and Zhang, Jianguo and Zheng, Wei-Shi and Hu, Jian-Fang},
  title = {{ReferDINO: Referring Video Object Segmentation with Visual Grounding Foundations}},
  booktitle = {Proceedings of the IEEE/CVF International Conference on Computer Vision (ICCV)},
  month = {October},
  year = {2025},
  pages = {20009--20019},
  url = {https://openaccess.thecvf.com/content/ICCV2025/html/Liang_ReferDINO_Referring_Video_Object_Segmentation_with_Visual_Grounding_Foundations_ICCV_2025_paper.html},
}

@inproceedings{liu2025ceres,
  author = {Liu, Haijing and Song, Zhiyuan and Wu, Hefeng and Pu, Tao and Wang, Keze and Lin, Liang},
  booktitle = {Advances in Neural Information Processing Systems},
  doi = {10.52202/085713-5395},
  pages = {161553--161584},
  publisher = {Curran Associates, Inc.},
  title = {{Robust Egocentric Referring Video Object Segmentation via Dual-Modal Causal Intervention}},
  url = {https://proceedings.neurips.cc/paper_files/paper/2025/file/ec7195f76444e0b08c45b39b30b60f83-Paper-Conference.pdf},
  volume = {38},
  year = {2025},
}

@inproceedings{ouyang2024actionvos,
  author = {Ouyang, Liangyang and Liu, Ruicong and Huang, Yifei and Furuta, Ryosuke and Sato, Yoichi},
  title = {{ActionVOS: Actions as Prompts for Video Object Segmentation}},
  booktitle = {Computer Vision -- ECCV 2024},
  year = {2024},
  pages = {216--235},
  doi = {10.1007/978-3-031-72684-2_13},
  publisher = {Springer},
  url = {https://doi.org/10.1007/978-3-031-72684-2_13},
}

@inproceedings{ravi2025sam2,
  author = {Ravi, Nikhila and Gabeur, Valentin and Hu, Yuan-Ting and Hu, Ronghang and Ryali, Chaitanya and Ma, Tengyu and Khedr, Haitham and R{\"a}dle, Roman and Rolland, Chloe and Gustafson, Laura and Mintun, Eric and Pan, Junting and Alwala, Kalyan Vasudev and Carion, Nicolas and Wu, Chao-Yuan and Girshick, Ross and Dollar, Piotr and Feichtenhofer, Christoph},
  title = {{SAM 2: Segment Anything in Images and Videos}},
  booktitle = {International Conference on Learning Representations},
  year = {2025},
  pages = {28085--28128},
  url = {https://proceedings.iclr.cc/paper_files/paper/2025/hash/45c1f6a8cbf2da59ebf2c802b4f742cd-Abstract-Conference.html},
}

@article{ren2024groundedsam,
  author = {Ren, Tianhe and Liu, Shilong and Zeng, Ailing and Lin, Jing and Li, Kunchang and Cao, He and Chen, Jiayu and Huang, Xinyu and Chen, Yukang and Yan, Feng and Zeng, Zhaoyang and Zhang, Hao and Li, Feng and Yang, Jie and Li, Hongyang and Jiang, Qing and Zhang, Lei},
  title = {{Grounded SAM: Assembling Open-World Models for Diverse Visual Tasks}},
  journal = {arXiv preprint arXiv:2401.14159},
  year = {2024},
  eprint = {2401.14159},
  archivePrefix = {arXiv},
  primaryClass = {cs.CV},
  doi = {10.48550/arXiv.2401.14159},
  url = {https://arxiv.org/abs/2401.14159},
}

@inproceedings{seo2020urvos,
  author = {Seo, Seonguk and Lee, Joon-Young and Han, Bohyung},
  title = {{URVOS: Unified Referring Video Object Segmentation Network with a Large-Scale Benchmark}},
  booktitle = {Computer Vision -- ECCV 2020},
  year = {2020},
  pages = {208--223},
  doi = {10.1007/978-3-030-58555-6_13},
  publisher = {Springer},
  url = {https://doi.org/10.1007/978-3-030-58555-6_13},
}

@inproceedings{tang2023egotracks,
  author = {Tang, Hao and Liang, Kevin J and Grauman, Kristen and Feiszli, Matt and Wang, Weiyao},
  booktitle = {Advances in Neural Information Processing Systems},
  doi = {10.52202/075280-3309},
  pages = {75716--75739},
  publisher = {Curran Associates, Inc.},
  title = {{EgoTracks: A Long-term Egocentric Visual Object Tracking Dataset}},
  url = {https://proceedings.neurips.cc/paper_files/paper/2023/file/ef01d91aa87e7701aa9c8dc66a2d5bdb-Paper-Datasets_and_Benchmarks.pdf},
  volume = {36},
  year = {2023},
}

@inproceedings{wang2026x2sam,
  author = {Wang, Hao and Qiao, Limeng and Zhang, Chi and Ma, Lin and Wan, Guanglu and Lan, Xiangyuan and Liang, Xiaodan},
  title = {{X2SAM: Any Segmentation in Images and Videos}},
  booktitle = {Computer Vision -- ECCV 2026},
  year = {2026},
  pages = {93--110},
  doi = {10.1007/978-3-032-37152-2_6},
  publisher = {Springer},
  url = {https://doi.org/10.1007/978-3-032-37152-2_6},
}

@article{yuan2026instructsam,
  author = {Yuan, Yuqian and Li, Wentong and Li, Zhaocheng and Lin, Yutong and Li, Juncheng and Tang, Siliang and Xiao, Jun and Zhuang, Yueting and Zhang, Wenqiao},
  title = {{InstructSAM: Segment Any Instance with Any Instructions}},
  journal = {arXiv preprint arXiv:2605.26102},
  year = {2026},
  eprint = {2605.26102},
  archivePrefix = {arXiv},
  primaryClass = {cs.CV},
  doi = {10.48550/arXiv.2605.26102},
  url = {https://arxiv.org/abs/2605.26102},
}

@article{yuan2026sa2va,
  author = {Yuan, Haobo and Li, Xiangtai and Zhang, Tao and Sun, Yueyi and Huang, Zilong and Xu, Shilin and Ji, Shunping and Tong, Yunhai and Qi, Lu and Feng, Jiashi and Yang, Ming-Hsuan},
  title = {{Sa2VA: Marrying SAM2 With MLLM for Dense Grounded Understanding of Images and Videos}},
  journal = {IEEE Transactions on Pattern Analysis and Machine Intelligence},
  year = {2026},
  volume = {48},
  number = {11},
  pages = {14922--14936},
  doi = {10.1109/tpami.2026.3720379},
  url = {https://doi.org/10.1109/tpami.2026.3720379},
}

@inproceedings{wu2022referformer,
 author = {Wu, Jiannan and Jiang, Yi and Sun, Peize and Yuan, Zehuan and Luo, Ping},
 title = {Language as Queries for Referring Video Object Segmentation},
 booktitle = {Proceedings of the IEEE/CVF Conference on Computer Vision and Pattern Recognition},
 year = {2022}, pages = {4974--4984}, doi = {10.1109/CVPR52688.2022.00492}
}

@inproceedings{hong2026virst,
 author = {Hong, Jihwan and Do, Jaeyoung},
 title = {{VIRST}: Video-Instructed Reasoning Assistant for {SpatioTemporal} Segmentation},
 booktitle = {Proceedings of the IEEE/CVF Conference on Computer Vision and Pattern Recognition},
 year = {2026}, pages = {3410--3420},
 url = {https://openaccess.thecvf.com/content/CVPR2026/html/Hong_VIRST_Video-Instructed_Reasoning_Assistant_for_SpatioTemporal_Segmentation_CVPR_2026_paper.html}
}

@inproceedings{darkhalil2022visor,
 author = {Darkhalil, Ahmad and Shan, Dandan and Zhu, Bin and Ma, Jian and Kar, Amlan and Higgins, Richard and Fidler, Sanja and Fouhey, David and Damen, Dima},
 title = {{EPIC-KITCHENS VISOR} Benchmark: {VIdeo} Segmentations and Object Relations},
 booktitle = {Advances in Neural Information Processing Systems},
 volume = {35}, year = {2022}, pages = {13745--13758}, doi = {10.52202/068431-0999}
}

@inproceedings{liu2023gres,
 author = {Liu, Chang and Ding, Henghui and Jiang, Xudong},
 title = {{GRES}: Generalized Referring Expression Segmentation},
 booktitle = {Proceedings of the IEEE/CVF Conference on Computer Vision and Pattern Recognition},
 year = {2023}, pages = {23592--23601}, doi = {10.1109/CVPR52729.2023.02259}
}

@inproceedings{wang2023holoassist,
  author = {Wang, Xin and Kwon, Taein and Rad, Mahdi and Pan, Bowen and Chakraborty, Ishani and Andrist, Sean and Bohus, Dan and Feniello, Ashley and Tekin, Bugra and Frujeri, Felipe Vieira and Joshi, Neel and Pollefeys, Marc},
  title = {{HoloAssist: an Egocentric Human Interaction Dataset for Interactive AI Assistants in the Real World}},
  booktitle = {Proceedings of the IEEE/CVF International Conference on Computer Vision (ICCV)},
  year = {2023},
  pages = {20270--20281},
  url = {https://openaccess.thecvf.com/content/ICCV2023/html/Wang_HoloAssist_an_Egocentric_Human_Interaction_Dataset_for_Interactive_AI_Assistants_ICCV_2023_paper.html},
}

@inproceedings{bohus2024sigma_vrw,
  author = {Bohus, Dan and Andrist, Sean and Saw, Nick and Paradiso, Ann and Chakraborty, Ishani and Rad, Mahdi},
  title = {{SIGMA: An Open-Source Interactive System for Mixed-Reality Task Assistance Research -- Extended Abstract}},
  booktitle = {2024 IEEE Conference on Virtual Reality and 3D User Interfaces Abstracts and Workshops (VRW)},
  year = {2024},
  pages = {889--890},
  doi = {10.1109/VRW62533.2024.00241},
  url = {https://doi.org/10.1109/VRW62533.2024.00241},
}

@inproceedings{shridhar2020alfred,
  author = {Shridhar, Mohit and Thomason, Jesse and Gordon, Daniel and Bisk, Yonatan and Han, Winson and Mottaghi, Roozbeh and Zettlemoyer, Luke and Fox, Dieter},
  title = {{ALFRED: A Benchmark for Interpreting Grounded Instructions for Everyday Tasks}},
  booktitle = {Proceedings of the IEEE/CVF Conference on Computer Vision and Pattern Recognition (CVPR)},
  year = {2020},
  pages = {10740--10749},
  url = {https://openaccess.thecvf.com/content_CVPR_2020/html/Shridhar_ALFRED_A_Benchmark_for_Interpreting_Grounded_Instructions_for_Everyday_Tasks_CVPR_2020_paper.html},
}

@inproceedings{videnovic2025distractor,
  author = {Videnovic, Jovana and Lukezic, Alan and Kristan, Matej},
  title = {{A Distractor-Aware Memory for Visual Object Tracking with SAM2}},
  booktitle = {Proceedings of the IEEE/CVF Conference on Computer Vision and Pattern Recognition (CVPR)},
  year = {2025},
  pages = {24255--24264},
  url = {https://openaccess.thecvf.com/content/CVPR2025/html/Videnovic_A_Distractor-Aware_Memory_for_Visual_Object_Tracking_with_SAM2_CVPR_2025_paper.html},
}

@article{liang2025longrvos,
  author = {Liang, Tianming and Jiang, Haichao and Yang, Yuting and Tan, Chaolei and Li, Shuai and Zheng, Wei-Shi and Hu, Jian-Fang},
  title = {{Long-RVOS: A Comprehensive Benchmark for Long-term Referring Video Object Segmentation}},
  journal = {arXiv preprint arXiv:2505.12702},
  year = {2025},
  eprint = {2505.12702},
  archivePrefix = {arXiv},
  doi = {10.48550/arXiv.2505.12702},
  url = {https://arxiv.org/abs/2505.12702},
}

@inproceedings{tokmakov2023vost,
  author = {Tokmakov, Pavel and Li, Jie and Gaidon, Adrien},
  title = {{Breaking the ``Object'' in Video Object Segmentation}},
  booktitle = {Proceedings of the IEEE/CVF Conference on Computer Vision and Pattern Recognition (CVPR)},
  year = {2023},
  pages = {22836--22845},
  url = {https://openaccess.thecvf.com/content/CVPR2023/html/Tokmakov_Breaking_the_Object_in_Video_Object_Segmentation_CVPR_2023_paper.html},
}

@inproceedings{lai2024lisa,
  title = {{LISA: Reasoning Segmentation via Large Language Model}},
  author = {Lai, Xin and Tian, Zhuotao and Chen, Yukang and Li, Yanwei and Yuan, Yuhui and Liu, Shu and Jia, Jiaya},
  year = {2024},
  booktitle = {Proceedings of the IEEE/CVF Conference on Computer Vision and Pattern Recognition (CVPR)},
  url = {https://openaccess.thecvf.com/content/CVPR2024/html/Lai_LISA_Reasoning_Segmentation_via_Large_Language_Model_CVPR_2024_paper.html},
  pages = {9579--9589},
}

@inproceedings{yan2024visa,
  title = {{VISA: Reasoning Video Object Segmentation via Large Language Models}},
  author = {Yan, Cilin and Wang, Haochen and Yan, Shilin and Jiang, Xiaolong and Hu, Yao and Kang, Guoliang and Xie, Weidi and Gavves, Efstratios},
  year = {2025},
  booktitle = {Computer Vision -- ECCV 2024},
  url = {https://doi.org/10.1007/978-3-031-72633-0_6},
  pages = {98--115},
  doi = {10.1007/978-3-031-72633-0_6},
  publisher = {Springer Nature Switzerland},
}

@inproceedings{cheng2022xmem,
  title = {{XMem: Long-Term Video Object Segmentation with an Atkinson-Shiffrin Memory Model}},
  author = {Cheng, Ho Kei and Schwing, Alexander G.},
  year = {2022},
  booktitle = {Computer Vision -- ECCV 2022},
  url = {https://doi.org/10.1007/978-3-031-19815-1_37},
  pages = {640--658},
  doi = {10.1007/978-3-031-19815-1_37},
  publisher = {Springer},
}

@inproceedings{zhou2024rmem,
  title = {{RMem: Restricted Memory Banks Improve Video Object Segmentation}},
  author = {Zhou, Junbao and Pang, Ziqi and Wang, Yu-Xiong},
  year = {2024},
  booktitle = {Proceedings of the IEEE/CVF Conference on Computer Vision and Pattern Recognition (CVPR)},
  url = {https://openaccess.thecvf.com/content/CVPR2024/html/Zhou_RMem_Restricted_Memory_Banks_Improve_Video_Object_Segmentation_CVPR_2024_paper.html},
  pages = {18602--18611},
}

@inproceedings{ding2025sam2long,
  title = {{SAM2Long: Enhancing SAM 2 for Long Video Segmentation with a Training-Free Memory Tree}},
  author = {Ding, Shuangrui and Qian, Rui and Dong, Xiaoyi and Zhang, Pan and Zang, Yuhang and Cao, Yuhang and Guo, Yuwei and Lin, Dahua and Wang, Jiaqi},
  year = {2025},
  booktitle = {Proceedings of the IEEE/CVF International Conference on Computer Vision (ICCV)},
  url = {https://openaccess.thecvf.com/content/ICCV2025/html/Ding_SAM2Long_Enhancing_SAM_2_for_Long_Video_Segmentation_with_a_ICCV_2025_paper.html},
  pages = {13614--13624},
}

@inproceedings{alansari2026sentry,
  title = {{SENTRY: SAM2-Enhanced Neighbor-Aware and Temporally Reasoned Memory for Visual Tracking}},
  author = {Alansari, Mohamad and Michael, Yonathan and AlMarzouqi, Hasan and Naseer, Muzammal and Werghi, Naoufel and Javed, Sajid},
  year = {2026},
  booktitle = {Computer Vision -- ECCV 2026},
  url = {https://doi.org/10.1007/978-3-032-37520-9_33},
  pages = {599--619},
  doi = {10.1007/978-3-032-37520-9_33},
  publisher = {Springer Nature Switzerland},
}

@inproceedings{li2023iti,
  title = {{Inference-Time Intervention: Eliciting Truthful Answers from a Language Model}},
  author = {Li, Kenneth and Patel, Oam and Vi{\'e}gas, Fernanda and Pfister, Hanspeter and Wattenberg, Martin},
  year = {2023},
  booktitle = {Advances in Neural Information Processing Systems},
  url = {https://papers.neurips.cc/paper_files/paper/2023/hash/81b8390039b7302c909cb769f8b6cd93-Abstract-Conference.html},
  pages = {41451--41530},
  volume = {36},
  doi = {10.52202/075280-1797},
}

@inproceedings{luo2023soc,
  author = {Luo, Zhuoyan and Xiao, Yicheng and Liu, Yong and Li, Shuyan and Wang, Yitong and Tang, Yansong and Li, Xiu and Yang, Yujiu},
  title = {{SOC: Semantic-Assisted Object Cluster for Referring Video Object Segmentation}},
  booktitle = {Advances in Neural Information Processing Systems},
  year = {2023},
  volume = {36},
  pages = {26425--26437},
  doi = {10.52202/075280-1149},
  url = {https://proceedings.neurips.cc/paper_files/paper/2023/hash/542c14ff4622e45384df40dc97b9cf90-Abstract-Conference.html},
}

@inproceedings{yan2024mutr,
  author = {Yan, Shilin and Zhang, Renrui and Guo, Ziyu and Chen, Wenchao and Zhang, Wei and Li, Hongyang and Qiao, Yu and Dong, Hao and He, Zhongjiang and Gao, Peng},
  title = {{Referred by Multi-Modality: A Unified Temporal Transformer for Video Object Segmentation}},
  booktitle = {Proceedings of the AAAI Conference on Artificial Intelligence},
  year = {2024},
  volume = {38},
  number = {6},
  pages = {6449--6457},
  doi = {10.1609/aaai.v38i6.28465},
  url = {https://ojs.aaai.org/index.php/AAAI/article/view/28465},
}

@inproceedings{lin2025glus,
  author = {Lin, Lang and Yu, Xueyang and Pang, Ziqi and Wang, Yu-Xiong},
  title = {{GLUS: Global-Local Reasoning Unified into A Single Large Language Model for Video Segmentation}},
  booktitle = {Proceedings of the IEEE/CVF Conference on Computer Vision and Pattern Recognition (CVPR)},
  month = {June},
  year = {2025},
  pages = {8658--8667},
  url = {https://openaccess.thecvf.com/content/CVPR2025/html/Lin_GLUS_Global-Local_Reasoning_Unified_into_A_Single_Large_Language_Model_CVPR_2025_paper.html},
}

@inproceedings{cuttano2025samwise,
  author = {Cuttano, Claudia and Trivigno, Gabriele and Rosi, Gabriele and Masone, Carlo and Averta, Giuseppe},
  title = {{SAMWISE: Infusing Wisdom in SAM2 for Text-Driven Video Segmentation}},
  booktitle = {Proceedings of the IEEE/CVF Conference on Computer Vision and Pattern Recognition (CVPR)},
  month = {June},
  year = {2025},
  pages = {3395--3405},
  url = {https://openaccess.thecvf.com/content/CVPR2025/html/Cuttano_SAMWISE_Infusing_Wisdom_in_SAM2_for_Text-Driven_Video_Segmentation_CVPR_2025_paper.html},
}

@inproceedings{wang2025rga3,
  author = {Wang, Haochen and Chen, Qirui and Yan, Cilin and Cai, Jiayin and Jiang, Xiaolong and Hu, Yao and Xie, Weidi and Gavves, Stratis},
  title = {{Object-centric Video Question Answering with Visual Grounding and Referring}},
  booktitle = {Proceedings of the IEEE/CVF International Conference on Computer Vision (ICCV)},
  month = {October},
  year = {2025},
  pages = {22274--22284},
  url = {https://openaccess.thecvf.com/content/ICCV2025/html/Wang_Object-centric_Video_Question_Answering_with_Visual_Grounding_and_Referring_ICCV_2025_paper.html},
}

\end{document}